\documentclass[a4paper,twoside]{article}

\usepackage{epsfig}
\usepackage{subcaption}
\usepackage{calc}
\usepackage{amssymb}
\usepackage{amstext}
\usepackage{amsmath}
\usepackage{amsthm}
\usepackage{multicol}
\usepackage{pslatex}
\usepackage{apalike}
\usepackage{algorithm2e}
\usepackage[bottom]{footmisc}
\usepackage{url}
\usepackage{booktabs} 
\usepackage{pgfplots} 
\pgfplotsset{compat=1.18} 
\usepackage{cuted}  
\usepackage{capt-of}
\usepackage{dblfloatfix} 
\usepackage{SCITEPRESS}     % Please add other packages that you may need BEFORE the SCITEPRESS.sty package.

\begin{document}

\title{Ordering Matters: Domain Sequence Outweighs Methods Choice in Continual Object Detection}

\author{\authorname{Daniela Duarte\sup{1,}\sup{2}\orcidAuthor{0009-0002-1373-1358} and Hugo Proença\sup{1,}\sup{2}\orcidAuthor{0000-0003-2551-8570}}
   \affiliation{\sup{1}University of Beira Interior, Covilhã, Portugal}
    \affiliation{\sup{2}IT: Instituto de Telecomunicações}
    \email{\{daniela.duarte, hugomcp\}@ubi.pt}
}

%\author{\authorname{Anonymous Author(s)}
%\affiliation{Anonymous Institution}
%\email{anonymous@anonymous.org}
%}


\abstract{Continual learning for object detection is studied almost exclusively in the class-incremental setting, while deployment usually fixes the set of categories and varies the acquisition conditions instead. In that domain-incremental setting, the sequence in which the domains are learned is a free parameter, and what it is worth has not been measured. To quantify it, we introduce PalletShift, a rendered dataset of five domains of pallet-handling scenes annotated with a single class. Under the naive protocol, the order of the domains moves $\mathrm{mAP}_{50}$ by up to $0.271$, more than switching from that protocol to EWC or LwF, and the effect shrinks as the method forgets less. Because the domain sequence can be optimized in advance, we propose a greedy heuristic that selects a near-optimal ordering in $n^{2}$ trainings instead of the $\Theta(n!)$ an exhaustive search requires.}

\onecolumn \maketitle \normalsize \setcounter{footnote}{0}

\begin{strip}
    \vspace{-34pt}
    \centering
    \includegraphics[width=\textwidth]{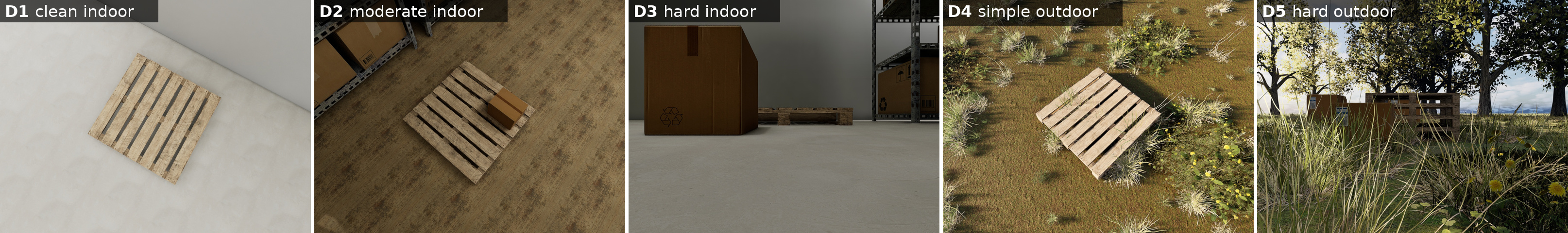}
    \captionof{figure}{One example image per domain of PalletShift. The three factors that
        define a domain change together along the sequence: the illumination,
        from uniform (D1) to a low sun casting long shadows (D5); the
        occlusion, from an isolated pallet to pallets hidden by boxes and
        vegetation; and the environment, from an enclosed room to an open
        outdoor scene.}
    \label{fig:domains}
    \vspace{18pt}
\end{strip}

\section{\uppercase{Introduction}}
\label{sec:introduction}

A deployed object detector does not meet a fixed world. The camera is replaced, the lighting changes, the operation moves outdoors, and the images the model receives stop resembling the ones it was trained on. Retraining from scratch at every such change is rarely affordable, so the model is updated on the new data instead. That update degrades what the model had already learned, a failure known as catastrophic forgetting. Continual learning studies how to contain it, mostly by storing examples of the past~\cite{chaudhry2019er}, by constraining the parameters that mattered to it~\cite{kirkpatrick2017ewc}, or by distilling the predictions of the previous model~\cite{li2016lwf}.

Research on continual learning has been distributed very unevenly across its three standard scenarios. A title-level search of the OpenAlex catalogue for 2017--2025 returns 1,286 works on class-incremental learning, against 126 on domain-incremental and 51 on task-incremental learning.\footnote{Counts obtained from the OpenAlex REST API\\ (\url{https://api.openalex.org}) on 6 August 2026, with duplicate titles removed.} Restricted to object detection, the same search returns 26 class-incremental works and only 7 domain-incremental ones. Yet the domain-incremental case is the one deployment most often imposes: the categories are typically fixed in advance, and what changes over time are the acquisition conditions.

Within that setting, one decision has received almost no attention: the order in which the domains are learned. Task order has been studied in continual learning for image classification~\cite{li2025optimal}, but not for detection. A deployment often has some freedom over the sequence: which site to instrument first, which season to record, which condition to annotate first. Unlike a replay buffer or a regularization term, these choices cost nothing. The established domain-incremental benchmarks~\cite{li2017pacs,lomonaco2017core50,peng2019domainnet} fix one sequence and report one number, so the value of the ordering is not measured. This paper measures it.

This requires a dataset in which the domains are defined exactly and every ordering can be compared on equal terms. We therefore generate PalletShift: five domains of pallet-handling scenes, rendered in Unreal Engine~5, with a single annotated class and an explicit record of the illumination, occlusion and environment that define each domain.

On PalletShift, the order of the domains moves $\mathrm{mAP}_{50}$ by up to $0.271$ under the naive protocol, more than switching from this protocol to EWC or LwF. That spread falls to $0.064$ under replay, so an ordering matters in proportion to how much the model forgets. The contributions of this paper are the following:

\begin{itemize}
        \setlength{\itemsep}{2pt}
    \item \textbf{PalletShift}, a domain-incremental object detection dataset of five rendered domains with explicitly recorded factors;
    \item \textbf{a benchmark of the ordering effect}, obtained by training every ordered prefix of the five domains for four continual-learning methods and two detectors, against a joint-training upper bound;
    \item \textbf{a greedy ordering heuristic}, which chooses a sequence before the alternatives are known, at quadratic instead of factorial cost, and whose advantage over a random search of the same cost is statistically significant.
\end{itemize}

\section{\uppercase{Background and Related Work}}
\label{sec:related-work}

\subsection{Continual Learning}

Of the three standard scenarios of continual learning \cite{vandeven2019three}, task-incremental and class-incremental learning change the set of classes along the sequence. In domain-incremental learning, the case considered here, the class set is fixed and what changes is the domain, that is, the conditions under which the images are acquired. The model is never told which domain a sample comes from, so a single set of parameters must serve every domain.

Methods against forgetting are grouped by what they constrain. \textbf{Regularization-based} methods penalize movement away from the previous solution, either in parameter space, as in EWC \cite{kirkpatrick2017ewc}, or in function space, as in Learning without Forgetting \cite{li2016lwf}. \textbf{Replay-based} methods interleave a bounded memory of earlier samples with the current task, as in Experience Replay \cite{chaudhry2019er}. \textbf{Architecture-based} methods assign disjoint parameters to different tasks \cite{mallya2018packnet}; they presuppose the task identity at inference, which the domain-incremental setting does not provide, and are therefore not considered. \textbf{Naive} sequential fine-tuning, with no mechanism against forgetting, and \textbf{joint} training on the pooled data provide the lower and upper bounds.

\subsection{Object Detection}

A detector must localize each object as well as classify it, and a shift in conditions can degrade the two independently. One-stage detectors such as YOLO \cite{redmon2016yolo} and two-stage detectors such as Faster R-CNN \cite{ren2015faster} place the parameters that classify and those that localize differently, so they need not forget in the same way; one representative of each is evaluated for that reason. The methods against forgetting do not carry over to detection unchanged: a distillation-based method must decide which outputs to distill \cite{shmelkov2017incremental}, and a replay buffer must store fully annotated images.

\subsection{Domain Shift}

The domains considered here are a case of covariate shift \cite{shimodaira2000covariate}: the classes are fixed, and only the distribution of the inputs changes. Domain adaptation \cite{ganin2015dann} and domain generalization \cite{zhou2023dgsurvey} both address this shift, but neither requires the model to remain accurate on the domains it has already left behind. Domain-incremental learning adds that requirement, and with it a variable that neither field encounters: the order in which the domains arrive determines how much of each earlier domain survives. Two orderings of the same domains produce the same final training data but not the same final model.

\subsection{Datasets}

\begin{figure*}[t]
    \centering
    \begin{minipage}[t]{0.635\textwidth}
        \vspace{0pt}
        \centering
        \footnotesize
        \setlength{\tabcolsep}{2.2pt}
        \captionof{table}{Datasets considered for this work. \emph{Images} counts the
            annotated images released with each dataset, training and test pooled;
            Digit-Five and the rotated variants of MNIST are assembled from other
            collections at sample sizes that vary between papers.}
        \label{tab:datasets}
        \begin{tabular}{lccccl}
            \toprule
            Dataset & Boxes & Classes & Domains & Images & Domain factor \\
            \midrule
            COCO 2017       & yes & 80  & --- & 123{,}287 & none annotated \\
            Pascal VOC 2007 & yes & 20  & --- & 9{,}963   & none annotated \\
            \midrule
            DomainNet       & no  & 345 & 6   & 586{,}575 & rendering style \\
            DN4IL           & no  & 100 & 6   & 86{,}544  & rendering style \\
            PACS            & no  & 7   & 4   & 9{,}991   & rendering style \\
            Digit-Five      & no  & 10  & 5   & ---       & source dataset \\
            Rotated MNIST   & no  & 10  & --- & ---       & applied rotation \\
            \midrule
            CORe50          & yes & 50  & 11  & 164{,}866 & background, lighting \\
            \midrule
            Ours            & yes & 1   & 5   & 10{,}000  & illumination, occlusion \\
            \bottomrule
        \end{tabular}
    \end{minipage}\hfill
    \begin{minipage}[t]{0.335\textwidth}
        \vspace{0pt}
        \centering
        \includegraphics[width=\linewidth]{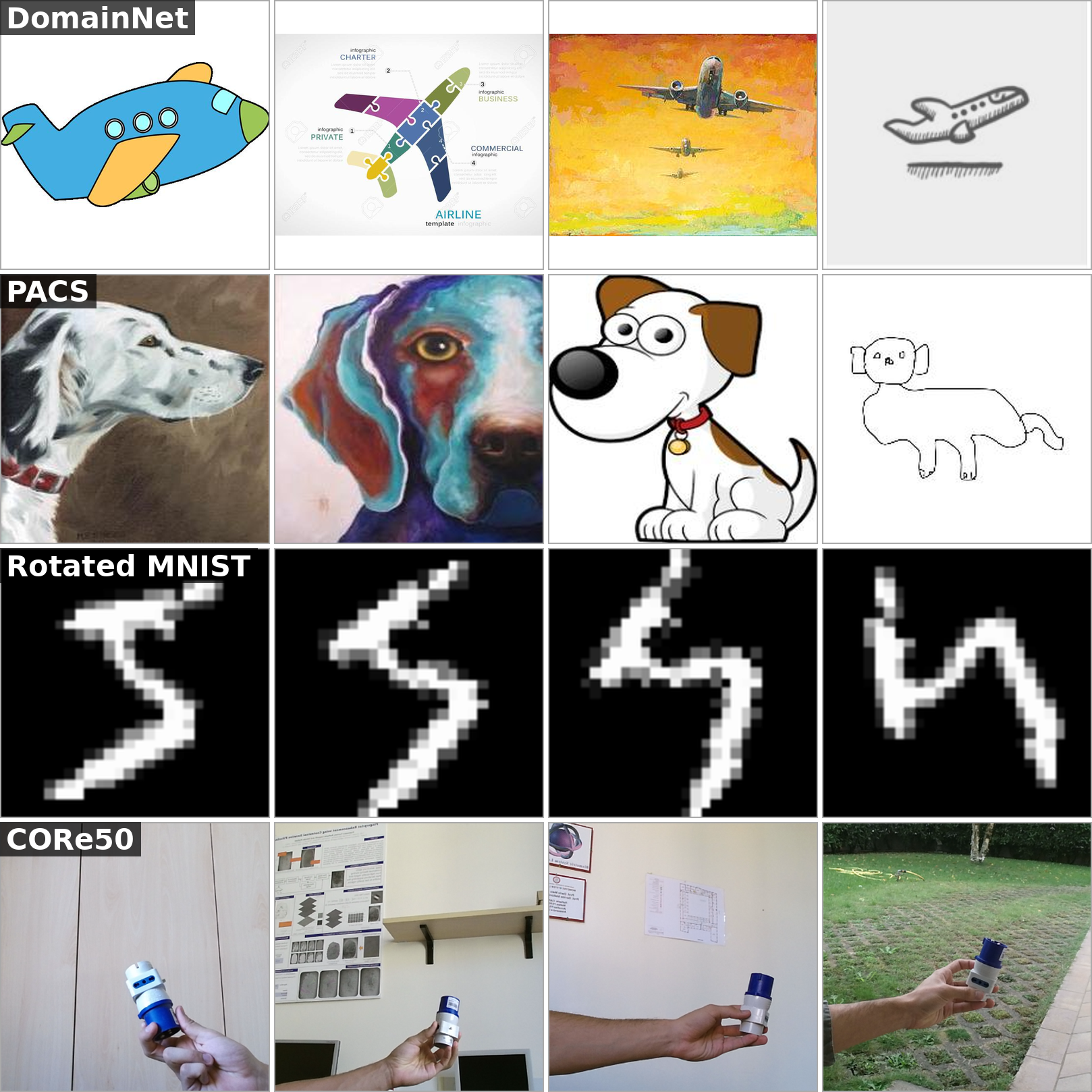}
        \caption{Four images of each dataset, one per domain: DomainNet
            \cite{peng2019domainnet}, of which DN4IL \cite{gowda2023dualcognitive}
            is a subset, PACS \cite{li2017pacs}, Rotated MNIST and CORe50
            \cite{lomonaco2017core50}, under CC BY 4.0.}
        \label{fig:dataset-examples}
    \end{minipage}
\end{figure*}

A dataset suitable for studying ordering in domain-incremental detection must satisfy two conditions at once: it must provide bounding box annotations, and it must be partitioned into domains that are visually distinct, share the same class set, and are individually large enough to train on. Table~\ref{tab:datasets} summarizes the datasets considered, and none of them satisfies both. COCO \cite{lin2014coco} and Pascal VOC \cite{everingham2010voc} annotate boxes but record no acquisition conditions, so any partition of them into domains would be invented.

The datasets built to study domain shift (Figure~\ref{fig:dataset-examples}) define domains but annotate no boxes. DomainNet \cite{peng2019domainnet} has strongly unbalanced domains, which would confound the change of domain with a change in the amount of data. DN4IL \cite{gowda2023dualcognitive} removes that imbalance but leaves about 110 training images per class in each domain, too few to train a detector. PACS \cite{li2017pacs} divides its images unevenly over four domains, leaving very few images per class in the smallest. The domains of Digit-Five and rotated MNIST \cite{peng2019domainnet} remain visually close to one another. In all of them a domain is a medium of depiction or a transformation applied to images that already exist, rather than a scene observed under different conditions, which is what a deployed system meets.

CORe50 \cite{lomonaco2017core50} comes closest: it was acquired for continual learning, provides bounding boxes, and its 11 sessions, 8 indoors and 3 outdoors, are real acquisition conditions. Its sessions, however, are not sufficiently distinct. Recorded with the same sensor and protocol, they leave the indoor--outdoor distinction as the only substantial environmental change, and the frames of a session are consecutive frames of a 15-second video, so they are strongly correlated. A sequence of such domains offers little for an ordering to act upon.

\section{\uppercase{Dataset}}
\label{sec:dataset}

\textbf{PalletShift}, shown in Figure~\ref{fig:domains}, is a dataset of five domains of pallet-handling scenes, rendered in Unreal Engine~5.7.4 and annotated with bounding boxes over a single class, the pallet. Three of the domains are indoor, set in an enclosed storage room, and two are outdoor. Each domain fixes a level of three factors (Table~\ref{tab:domains}), the illumination, the degree of occlusion and the environment, as a real deployment condition would. Difficulty grows within each environment, D1 to D3 indoors and D4 to D5 outdoors, with D4 deliberately kept easy so that the change of environment is not confounded with a further increase in difficulty.

Rendering the scenes rather than photographing them records the exact level of every factor, balances each domain by construction over the object models, the materials and the camera regimes, and gives every domain the same number of images, $2{,}000$. A sequence of domains is therefore not also a sequence of increasing or decreasing amounts of data, which would compete with the ordering as an explanation of any observed effect.

The single class is likewise deliberate. A domain-incremental problem keeps the class set fixed by definition, so one category does not weaken the setting. It removes a confound: with several categories, a difference between two orderings could come from the categories, which differ in difficulty and need not keep the same frequency along the sequence.

\subsection{Generation}

Three pallet models, one wooden and two plastic, are used throughout, and three camera regimes are drawn in equal proportion: a \emph{pocket} view between $0.4$ and $1.2$~m above the ground, imitating the fork-level camera of a forklift, an \emph{overhead} view with elevations between $20^{\circ}$ and $60^{\circ}$, and a \emph{surveillance} view between $65^{\circ}$ and $85^{\circ}$. D4 omits the pocket view, since at fork height the camera would sit within the grass and make an occluded domain of one meant not to be.

Occluders are placed to bring the occlusion of a pallet, measured in screen space, into the interval of its domain. Each annotation is the axis-aligned envelope of the eight projected corners of a pallet, clipped to the frame. Boxes are amodal, each pallet of a stack contributing its own, so occlusion alters the appearance of an object without degrading its label, and a drop in performance can be read as forgetting rather than as missing ground truth. The frames are rendered at $1920 \times 1080$ and released as JPEG.

\begin{table*}[t]
    \centering
    \small
    \caption{Factors defining the five domains of PalletShift. Indoor light intensities are given in parentheses, in engine units. Occlusion is the fraction of the projected area of the pallet covered by an occluder, measured in screen space and capped at $35\%$ in the pocket view; stacking gives the range of levels and its probability, in the pocket and overhead views only.}
    \label{tab:domains}
    \begin{tabular}{lllllll}
        \toprule
        \textbf{Dom.} & \textbf{Env.} & \textbf{Illumination} & \textbf{Occlusion} & \textbf{Stacking} & \textbf{Surfaces} & \textbf{Background} \\
        \midrule
        D1 & Indoor  & Uniform ($8.0$)    & None               & None               & $3$ walls, $3$ floors & Walls \\
        D2 & Indoor  & Directional ($5.0$) & $5$--$35\%$        & None               & $3$ walls, $3$ floors & Shelving, $4$ sides \\
        D3 & Indoor  & Lateral, one side ($3.0$) & $15$--$60\%$       & $2$--$3$, $p=0.75$ & $3$ walls, $3$ floors & Shelving, $4$ sides \\
        D4 & Outdoor & Open sky           & None               & None               & $3$ grounds           & Sky, short grass \\
        D5 & Outdoor & Low sun, shadows   & $15$--$60\%$, veg. & $2$--$5$, $p=0.75$ & $3$ grounds           & Trees, $0$--$5$ boxes \\
        \bottomrule
    \end{tabular}
\end{table*}

\subsection{Statistics}

Each domain contains $2{,}000$ images. The three domains without stacking hold exactly one instance per image, whereas D3 and D5 average $1.75$ and $2.25$, which gives $13{,}998$ instances in total.

\begin{figure*}[t]
    \centering
    \includegraphics[width=\textwidth]{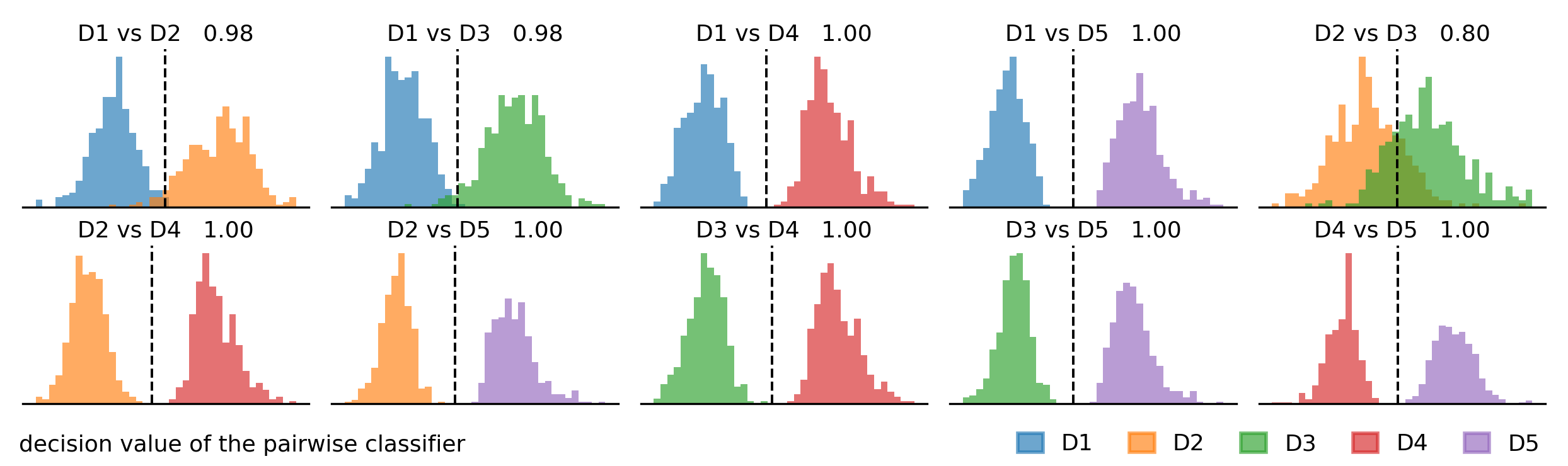}
    \caption{Separability of every pair of domains. A logistic regression
        is fitted on ResNet50 embeddings of $400$ images per domain; each
        panel shows the out-of-fold decision values of a pair, with the
        boundary dashed and the accuracy in the title.}
    \label{fig:discriminant}
\end{figure*}

The domains are also separable in appearance, which is what a domain-incremental setting requires of them. A linear classifier trained on ResNet50 embeddings of $400$ images per domain assigns an image to its own domain with an accuracy of $0.92$, against a chance level of $0.20$, and a binary classifier separates any pair with an accuracy of at least $0.98$, the single exception being D2 and D3 at $0.80$, as Figure~\ref{fig:discriminant} shows. Those two domains share the room, the shelving and the object catalogue, and differ only in the illumination and the occlusion.

\section{\uppercase{Proposed Method}}
\label{sec:proposed_method}

The number of orderings grows factorially with the number of domains, and a deployed system cannot evaluate them all: it has to choose one ordering before the alternatives are known.

The criterion is the performance of the current model on the domains it has not yet been trained on. It is measured without further training. The next domain is the one on which the model is already strongest. A static measure of similarity between the domains cannot replace this criterion. Such a measure is symmetric, whereas transfer is not, and the two disagree in practice, as Section~\ref{sec:results} shows.

\begin{algorithm}[t]
    \SetAlgoLined
    \DontPrintSemicolon
    \SetKwFor{ForEach}{for each}{do}{end}
    \KwIn{set of domains $S$; models trained on the prefixes visited}
    \KwOut{an ordering $\pi$ of $S$}
    \ForEach{$s \in S$}{
        $\pi_s \leftarrow (s)$\;
        \While{$|\pi_s| < |S| - 1$}{
            $R \leftarrow S \setminus \pi_s$\;
            train on $\pi_s$, evaluate on every $d \in R$\;
            $\pi_s \leftarrow \pi_s \frown \arg\max_{d \in R} \mathrm{mAP}_{50}(\pi_s, d)$\;
        }
        append the one remaining domain to $\pi_s$\;
    }
    \Return $\arg\max_{s \in S} \mathrm{mAP}_{50}(\pi_s, T_S)$\;
    \caption{Greedy construction of a domain ordering. $T_S$ is the test set aggregated over $S$.}
    \label{alg:greedy}
\end{algorithm}

Algorithm~\ref{alg:greedy} states the procedure. It builds one path per starting domain, because the criterion cannot choose the first one: no model exists yet. Its two levels use disjoint test sets (Section~\ref{sec:setup}): an intermediate decision uses the test set specific to a domain not yet visited, and the final comparison of the $|S|$ paths uses the aggregated set. A domain is therefore never selected on the images on which its sequence is later scored, and no training image is used at either level.

A sequence cannot be trained without first training all of its prefixes, so evaluating every ordering of $n$ domains requires one model for each ordered prefix, $\sum_{k=1}^{n} n!/(n-k)!$ trainings in total, which grows as $\Theta(n!)$ and gives $325$ for $n = 5$. The heuristic trains one model of each length per path, $n^{2}$ in total, or $25$ for $n = 5$; the $n^{2}(n-1)/2$ evaluations that accompany them, $50$ for $n = 5$, involve no training, and their cost is negligible.

The heuristic assumes that a small labelled sample of every domain exists before the sequence starts, here the domain-specific test set, while the training data of a domain arrives only when that domain is reached.

\section{\uppercase{Experimental Setup}}
\label{sec:setup}

\subsection{Partitioning}

\begin{figure}[t]
    \centering
    \begin{subfigure}{\linewidth}
        \centering
        \includegraphics[width=\linewidth]{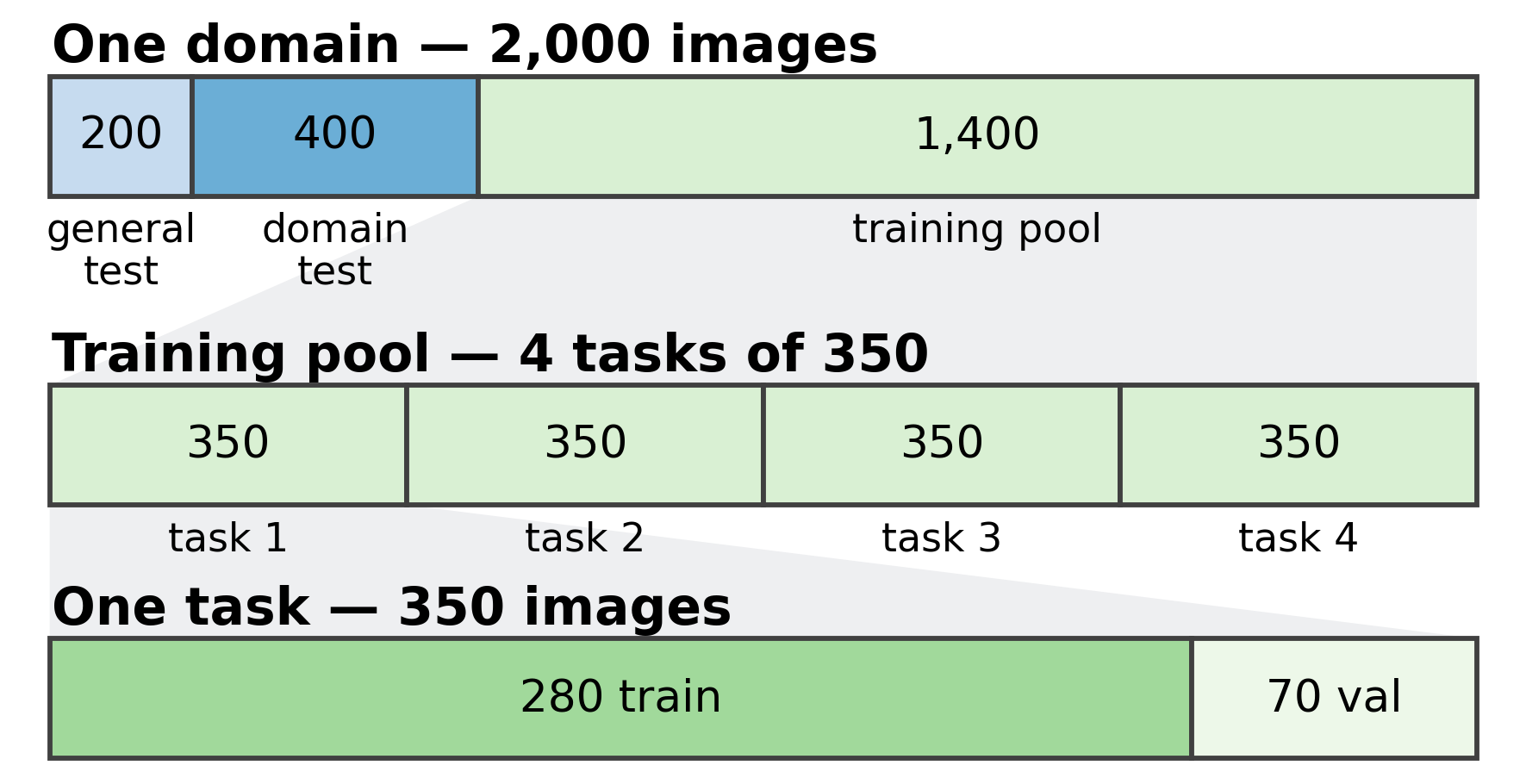}
        \caption{}
    \end{subfigure}\\[3pt]
    \begin{subfigure}{\linewidth}
        \centering
        \includegraphics[width=\linewidth]{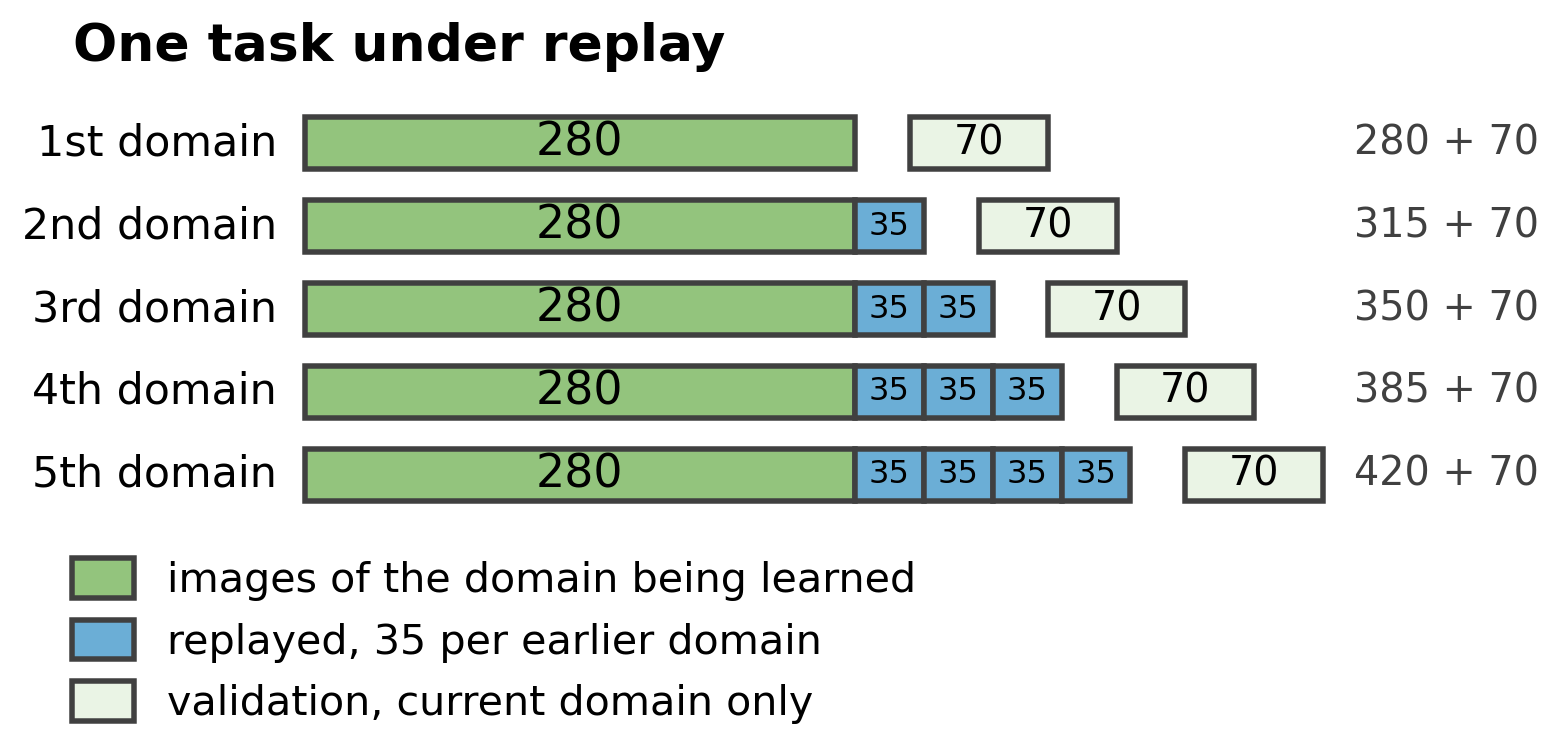}
        \caption{}
    \end{subfigure}
    \caption{(a) How the $2{,}000$ images of a domain are divided. The five
        general test sets are pooled into a single set of $1{,}000$ images. (b) The training
        split of one task under replay, at each position of a five-domain
        sequence; the replayed images are resampled at every task.}
    \label{fig:splits}
\end{figure}

Each PalletShift domain is divided deterministically into two test sets and a training pool, all disjoint, as Figure~\ref{fig:splits}(a) shows. The training pool arrives as four tasks, so learning is incremental within a domain as well as across domains, and a change of domain is one increment among several rather than the only change in the training data. No test image is seen during training, and all orderings are evaluated on the same test images, so a difference between two orderings cannot come from the data used to measure it.

Replay is the one method that departs from this division, as Figure~\ref{fig:splits}(b) shows: every task receives thirty-five extra training images from each domain already visited, ten percent of a task, drawn at random from the training pool of that domain. Since these images are added rather than substituted, replay sees more data than the other methods, $7{,}000$ training-image presentations over a five-domain sequence against $5{,}600$, and its results have to be read with that advantage in mind.

\subsection{Training Protocol}

The first task of a sequence starts from weights pretrained on COCO, and the weights that end a task initialize the next one, within and across domains. YOLO11n~\cite{jocher2024yolo11} runs at an input resolution of $320$ pixels; Faster R-CNN, with a MobileNetV3-Large FPN backbone and a two-class head, keeps the resolution of its own pipeline, which rescales the shorter side to $800$ pixels. Both use a batch size of eight, and each task is trained for at most fifty epochs with an early-stopping patience of five. YOLO11n keeps the optimizer and learning-rate schedule of its implementation; Faster R-CNN is trained with SGD at momentum $0.9$, weight decay $10^{-4}$ and a learning rate of $5 \times 10^{-4}$, halved every ten epochs. On a single NVIDIA GeForce GTX 1080, training one domain takes about four minutes for YOLO11n under the naive protocol, so the exhaustive grid of one configuration takes about a day of training and the heuristic under two hours.

Four continual-learning methods are compared on YOLO11n, and Faster R-CNN is trained with the naive protocol only. EWC adds a penalty on the squared distance of each parameter to its value at the end of the previous task, weighted by the diagonal Fisher information accumulated over tasks, with $\lambda = 1{,}000$. LwF adds a distillation term against the model that ended the previous task: a temperature-scaled cross-entropy on the classification outputs at $T = 4$ and an $L_1$ term of equal weight on the box outputs, entering the loss with a weight of ten; its patience is raised to ten epochs. Performance is reported as $\mathrm{mAP}_{50}$, which with a single class is the average precision for the pallet.

\section{\uppercase{Results}}
\label{sec:results}

\subsection{Transfer Between Domains}

Table~\ref{tab:transfer} reports, for every ordered pair of domains, the $\mathrm{mAP}_{50}$ obtained by a model trained on the domain of the row and evaluated on the domain of the column. Every one of those models is a YOLO11n trained on a single domain, so no continual-learning method is involved and the entries measure only what one domain teaches about another; the values are the mean of the three seeds of the naive protocol. Two properties of the table govern everything that follows.

The first is that transfer is asymmetric: averaged over the ten pairs, the two directions of a pair differ by $0.411$. The separability reported in Section~\ref{sec:dataset}, which assigns a single number to a pair of domains, was compared with transfer over the $m = 10$ unordered pairs, each pair being summarized by the mean of its two directions. Only the order of the pairs is meaningful in that comparison, so the agreement between the two is measured by Spearman's rank correlation: writing $d_i$ for the difference between the rank of the $i$-th pair by separability and its rank by transfer,
\begin{equation}
    \rho = 1 - \frac{6 \sum_{i=1}^{m} d_i^{2}}{m\,(m^{2}-1)} .
    \label{eq:spearman}
\end{equation}
It gives $\rho = -0.48$: how different two domains look says little, and if anything the wrong thing, about what one teaches about the other.

The second is that the domains on which an untrained model performs worst are the ones that teach most. D3 and D5 have the highest \emph{out} and the lowest \emph{in} values of Table~\ref{tab:transfer}, D4 and D1 the reverse.

\begin{table}[t]
    \centering
    \footnotesize
    \setlength{\tabcolsep}{3.5pt}
    \caption{Transfer between domains ($\mathrm{mAP}_{50}$, mean of three seeds). \emph{Out} is the mean of a row, \emph{in} the mean of a column.}
    \label{tab:transfer}
    \begin{tabular}{lrrrrrr}
        \toprule
        & \textbf{D1} & \textbf{D2} & \textbf{D3} & \textbf{D4} & \textbf{D5} & \textbf{out} \\
        \midrule
        \textbf{D1} & ---   & 0.823 & 0.416 & 0.867 & 0.158 & 0.566 \\
        \textbf{D2} & 0.980 & ---   & 0.506 & 0.965 & 0.237 & 0.672 \\
        \textbf{D3} & 0.949 & 0.944 & ---   & 0.866 & 0.306 & \textbf{0.766} \\
        \textbf{D4} & 0.701 & 0.667 & 0.346 & ---   & 0.271 & 0.496 \\
        \textbf{D5} & 0.702 & 0.723 & 0.547 & 0.995 & ---   & 0.742 \\
        \midrule
        \textbf{in} & 0.833 & 0.790 & 0.454 & \textbf{0.923} & \textbf{0.243} & \\
        \bottomrule
    \end{tabular}
\end{table}

\subsection{Ordering, Method and Model}

Table~\ref{tab:methods} summarizes the $120$ orderings for each configuration, against the joint-training upper bound.

\begin{figure}[t]
    \centering
    \includegraphics[width=\linewidth]{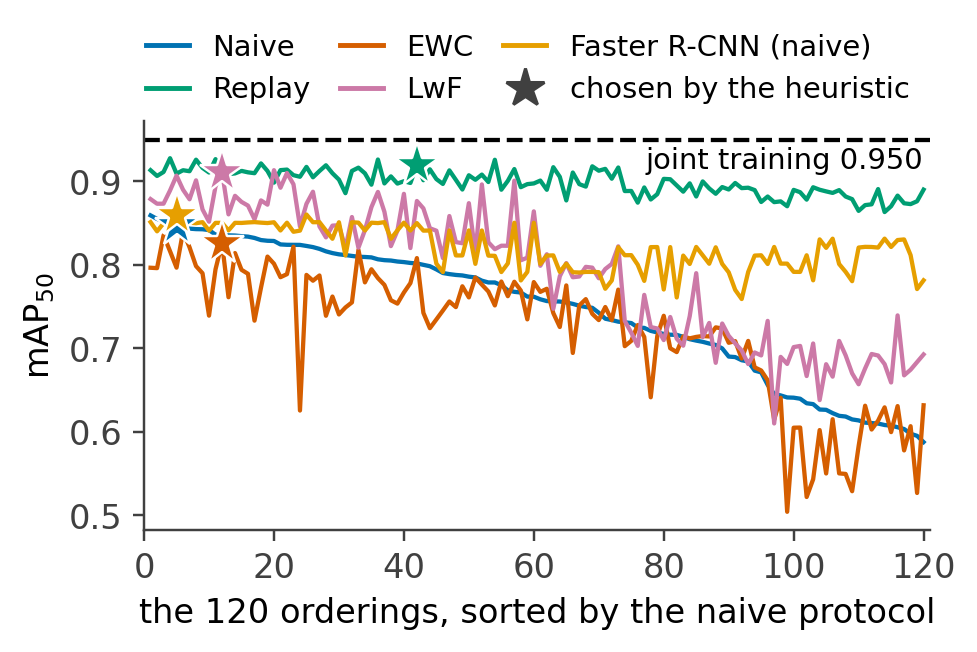}
    \caption{The $120$ orderings, sorted by the $\mathrm{mAP}_{50}$ of naive YOLO11n; stars mark the heuristic's selections.}
    \label{fig:profiles}
\end{figure}

The more informative quantity is not the mean but the spread. Under the naive protocol the range is $0.271$, an order of magnitude larger than the disagreement between seeds on a given ordering, a standard deviation of $0.026$ on average, so the effect of the ordering is not a seed artefact. Under EWC the range is $0.336$ and under LwF $0.303$. In those three configurations the choice of ordering is worth more than the choice between the methods themselves. Replay and the naive protocol on Faster R-CNN behave differently: their ranges are $0.064$ and $0.101$. Ordering therefore matters in proportion to how much the model forgets, and acts as a substitute for memory rather than as an addition to it. Figure~\ref{fig:profiles} shows the same over every ordering: the curves of EWC and LwF descend with the naive one, so an ordering that is good for one of them is good for the others, while replay and Faster R-CNN stay nearly flat.

Two results are negative. The first is that EWC, at the penalty weight used and on this dataset, is worse than the naive protocol it is meant to improve, $0.721$ against $0.746$, and is the weakest configuration in $84$ of the $120$ orderings. Its penalty accumulates over the twenty tasks of a sequence, and what it costs in plasticity on the domain being learned exceeds what it recovers on the domains already visited; a smaller weight, or a Fisher matrix re-estimated at each domain, may behave differently. EWC improves on the naive protocol in twelve of the thirty worst orderings, those that place D3 early, and in none of the thirty best: a method whose benefit appears only when the sequence is badly chosen is worth less than choosing the sequence well.

The second is that the model matters as much as the method. Faster R-CNN, trained with the naive protocol and no continual mechanism at all, is above naive YOLO11n on $115$ of the $120$ orderings, so part of what the continual methods are introduced to provide is already supplied by the detector. The two pipelines differ in input resolution and in the implementation of their metrics, so this compares two detectors rather than two architectures.

\begin{table}[t]
    \centering
    \footnotesize
    \setlength{\tabcolsep}{3.2pt}
    \caption{Each configuration over the $120$ orderings, on the aggregated test set; \emph{range} is the best minus the worst ordering. Values are means over the available seeds: three for naive YOLO11n, two for replay and EWC, one for the rest.}
    \label{tab:methods}
    \begin{tabular}{llrrrr}
        \toprule
        \textbf{Model} & \textbf{Method} & \textbf{mean} & \textbf{min} & \textbf{max} & \textbf{range} \\
        \midrule
        YOLO11n      & Naive  & 0.746 & 0.588 & 0.859 & 0.271 \\
        YOLO11n      & Replay & \textbf{0.899} & \textbf{0.863} & \textbf{0.928} & \textbf{0.064} \\
        YOLO11n      & EWC    & 0.721 & 0.504 & 0.840 & 0.336 \\
        YOLO11n      & LwF    & 0.790 & 0.610 & 0.914 & 0.303 \\
        Faster R-CNN & Naive  & 0.821 & 0.759 & 0.860 & 0.101 \\
        \midrule
        YOLO11n      & Joint  & 0.950 & --- & --- & --- \\
        \bottomrule
    \end{tabular}
\end{table}

\subsection{Quality of the Selected Ordering}

The heuristic of Section~\ref{sec:proposed_method} was applied to every subset of three, four and five domains, under the naive protocol and for each of its three seeds. Table~\ref{tab:cost} compares its selection with the exhaustive ranking of each subset.

\begin{table}[t]
    \centering
    \footnotesize
    \setlength{\tabcolsep}{3pt}
    \caption{Cost and quality of the search for $n$ domains, in trainings. \emph{Best} counts runs where the heuristic found the best ordering, \emph{worst rank} is its lowest position and \emph{gap} its largest $\mathrm{mAP}_{50}$ gap to the best; naive, three seeds.}
    \label{tab:cost}
    \begin{tabular}{rrr@{\hspace{10pt}}ccc}
        \toprule
        $n$ & \textbf{Exhaustive} & \textbf{Heuristic} & \textbf{Best} & \textbf{Worst rank} & \textbf{Gap} \\
        \midrule
        3  & 15            & 9   & 27/30 & 2   & 0.019 \\
        4  & 64            & 16  & 7/15  & 3   & 0.025 \\
        5  & 325           & 25  & 1/3   & 12  & 0.030 \\
        6  & 1{,}956       & 36  & ---   & --- & ---   \\
        8  & 109{,}600     & 64  & ---   & --- & ---   \\
        10 & 9{,}864{,}100 & 100 & ---   & --- & ---   \\
        \bottomrule
    \end{tabular}
\end{table}

The same procedure was applied to the other three methods and to Faster R-CNN, and Table~\ref{tab:heuristic} reports the nine runs. In all of them the selected ordering lies within $0.030\ \mathrm{mAP}_{50}$ of the best, so the criterion depends neither on the method nor on the model.

\begin{table}[t]
    \centering
    \footnotesize
    \setlength{\tabcolsep}{2.5pt}
    \caption{The ordering selected by the heuristic in each of the nine runs. \emph{Gap} is its difference in $\mathrm{mAP}_{50}$ to the best of the $120$, \emph{rank} its position among them, and $p = \mathrm{rank}/120$ the probability of reaching that rank at random.}
    \label{tab:heuristic}
    \begin{tabular}{llrrr}
        \toprule
        \textbf{Run} & \textbf{Selected ordering} & \textbf{gap} & \textbf{rank} & $\boldsymbol{p}$ \\
        \midrule
        Naive, seed 0  & D4--D1--D2--D3--D5 & 0.009 & 2 & 0.017 \\
        Naive, seed 1  & D2--D1--D4--D3--D5 & 0.000 & 1 & 0.008 \\
        Naive, seed 2  & D4--D1--D2--D3--D5 & 0.030 & 12 & 0.100 \\
        Replay, seed 0 & D3--D2--D1--D4--D5 & 0.005 & 5 & 0.042 \\
        Replay, seed 1 & D1--D4--D2--D3--D5 & 0.004 & 8 & 0.067 \\
        EWC, seed 0    & D1--D2--D4--D3--D5 & 0.018 & 4 & 0.033 \\
        EWC, seed 1    & D2--D4--D1--D3--D5 & 0.009 & 2 & 0.017 \\
        LwF            & D1--D2--D4--D3--D5 & 0.002 & 2 & 0.017 \\
        Faster R-CNN   & D4--D1--D2--D3--D5 & 0.000 & 2 & 0.017 \\
        \bottomrule
    \end{tabular}
\end{table}

\subsection{Is the Selection Better Than Chance?}
\label{sec:significance}

To verify that the heuristic's performance is not a product of luck, we analyze the rank $R$ of its selected sequences across the nine runs (Table~\ref{tab:heuristic}), where $R=1$ is the optimal sequence among the $N=120$ orderings. The heuristic achieved a mean rank of $\bar{R} = 4.22$, which we evaluate against two null hypotheses.

\textbf{Hypothesis 1: Pure Random Choice.}
If the heuristic provided no advantage, it would be equivalent to picking one sequence uniformly at random. The expected rank would be:
\begin{equation}
    \Pr(R \le r) = \frac{r}{N}, \qquad \mathbb{E}[R] = \frac{N+1}{2} = 60.5 .
    \label{eq:null1}
\end{equation}
Fisher's method combines the nine $p$-values of Table~\ref{tab:heuristic}, each obtained from Eq.~\ref{eq:null1}. The statistic $\chi^{2} = -2\sum_{i=1}^{9} \ln p_i = 65.5$ follows a $\chi^{2}$ distribution with $18$ degrees of freedom, which gives $p = 2.6 \times 10^{-7}$ and rejects the first hypothesis.

\textbf{Hypothesis 2: Cost-Equivalent Random Search.}
The heuristic trains $25$ models, a budget that would instead buy $m = 5$ complete random orderings, of which a search would keep the best: its rank is $R_m = \min(R_1, \dots, R_m)$, distributed as
\begin{equation}
    \Pr(R_m \le r) = 1 - \frac{\binom{N-r}{m}}{\binom{N}{m}} , \qquad
    \mathbb{E}[R_m] = \frac{N+1}{m+1} = 20.2 .
    \label{eq:null2}
\end{equation}
The baseline to beat is therefore $20.2$, not $60.5$, and the heuristic still reaches $\bar{R} = 4.22$. In $200{,}000$ simulations of that budget-matched search, a mean rank of $4.22$ or lower occurred in $2 \times 10^{-5}$ of the repetitions: $25$ trainings guided by the heuristic are more effective than $25$ spent at random. All nine selected orderings end with D5, which suggests a shortcut: place the hardest domains last. Rules that do so, or that order the domains from easy to hard, reach mean ranks between $19.2$ and $24.8$, close to the random search, so knowing which domains are hard is not enough; the heuristic, which also uses the aggregated test set to pick among its candidates, reaches $4.22$.

\textbf{Qualifications.}
A single run is not necessarily significant on its own, the individual $p$-values running from $0.042$ to $0.42$; the strength of the result lies in the consistency of the nine, all inside the best twelve of the $120$. The runs are also treated as independent, although they share the dataset, splits and domains.

\subsection{Discussion and Limitations}

PalletShift is rendered, and every number above was measured inside that regime. The comparison between orderings is internal, since the same images, annotations and protocol serve all $120$ permutations, so the ranges of Table~\ref{tab:methods} cannot come from the gap between rendered and real data; whether the effect survives on real footage is not established.

The setting is also narrow. A single class makes forgetting appear as degraded localization and never as class confusion, so nothing here speaks to new categories. LwF and Faster R-CNN used one seed, so their spread over the orderings is not characterized.

\section{\uppercase{Conclusions}}
\label{sec:conclusion}

This paper asks how much the order in which domains are learned matters in domain-incremental object detection. To answer it, we introduce PalletShift, a controlled dataset of five domains of pallet-handling scenes with a single annotated class, designed so that the effect of a domain shift can be separated from every other source of variation. An exhaustive evaluation over the $120$ orderings and five configurations shows that the order acts as a substitute for memory rather than as an addition to it, which makes it valuable exactly where memory is unavailable. To avoid the combinatorial cost of identifying the best sequence, we propose a greedy heuristic that reduces the search from $\Theta(n!)$ trainings to $\Theta(n^{2})$: for five domains, $25$ instead of $325$. The heuristic maximizes forward transfer at each step, and is never told which domain is difficult. It selected a sequence among the five best of the $120$ in seven of the nine runs, and never outside the twelve best; its advantage over a random search of the same cost is statistically significant, at $p = 2 \times 10^{-5}$. The order of the domains is therefore a decision that can be taken in advance, and taken cheaply, wherever the sequence of conditions is under the practitioner's control. As future work, we should validate the obtained results in additional synthetic and real domains with joint/disjoint data covariates. \looseness=-1

\section*{\uppercase{Acknowledgements}}

This work is funded by national funds through FCT – Fundação para a Ciência e a Tecnologia, I.P., and, when eligible, co-funded by EU funds under project/support UID/50008/2025 – Instituto de Telecomunicações, \url{https://doi.org/10.54499/UID/50008/2025}.

\bibliographystyle{apalike}
{\small
\bibliography{example}}

\begin{thebibliography}{}

\bibitem[Chaudhry et~al., 2019]{chaudhry2019er}
Chaudhry, A. et~al. (2019).
\newblock On tiny episodic memories in continual learning.
\newblock {\em arXiv:1902.10486}.

\bibitem[Everingham et~al., 2010]{everingham2010voc}
Everingham, M. et~al. (2010).
\newblock The {Pascal} visual object classes ({VOC}) challenge.
\newblock {\em IJCV}, 88:303--338.

\bibitem[Ganin and Lempitsky, 2015]{ganin2015dann}
Ganin, Y. and Lempitsky, V. (2015).
\newblock Unsupervised domain adaptation by backpropagation.
\newblock In {\em ICML}, pages 1180--1189.

\bibitem[Gowda et~al., 2023]{gowda2023dualcognitive}
Gowda, S. et~al. (2023).
\newblock Dual cognitive architecture: Incorporating biases and multi-memory
  systems for lifelong learning.
\newblock {\em TMLR}.

\bibitem[Jocher and Qiu, 2024]{jocher2024yolo11}
Jocher, G. and Qiu, J. (2024).
\newblock Ultralytics {YOLO11}.
\newblock \newline\url{https://github.com/ultralytics/ultralytics}.

\bibitem[Kirkpatrick et~al., 2017]{kirkpatrick2017ewc}
Kirkpatrick, J. et~al. (2017).
\newblock Overcoming catastrophic forgetting in neural networks.
\newblock {\em PNAS}, 114:3521--3526.

\bibitem[Li et~al., 2017]{li2017pacs}
Li, D. et~al. (2017).
\newblock Deeper, broader and artier domain generalization.
\newblock In {\em ICCV}, pages 5542--5550.

\bibitem[Li and Hiratani, 2025]{li2025optimal}
Li, Z. and Hiratani, N. (2025).
\newblock Optimal task order for continual learning of multiple tasks.
\newblock In {\em ICML}, pages 34578--34603.

\bibitem[Li and Hoiem, 2016]{li2016lwf}
Li, Z. and Hoiem, D. (2016).
\newblock Learning without forgetting.
\newblock In {\em ECCV}, pages 614--629.

\bibitem[Lin et~al., 2014]{lin2014coco}
Lin, T.-Y. et~al. (2014).
\newblock Microsoft {COCO}: Common objects in context.
\newblock In {\em ECCV}, pages 740--755.

\bibitem[Lomonaco and Maltoni, 2017]{lomonaco2017core50}
Lomonaco, V. and Maltoni, D. (2017).
\newblock {CORe50}: A new dataset and benchmark for continuous object
  recognition.
\newblock In {\em CoRL}, pages 17--26.

\bibitem[Mallya and Lazebnik, 2018]{mallya2018packnet}
Mallya, A. and Lazebnik, S. (2018).
\newblock {PackNet}: Adding multiple tasks to a single network by iterative
  pruning.
\newblock In {\em CVPR}, pages 7765--7773.

\bibitem[Peng et~al., 2019]{peng2019domainnet}
Peng, X. et~al. (2019).
\newblock Moment matching for multi-source domain adaptation.
\newblock In {\em ICCV}, pages 1406--1415.

\bibitem[Redmon et~al., 2016]{redmon2016yolo}
Redmon, J. et~al. (2016).
\newblock You only look once: Unified, real-time object detection.
\newblock In {\em CVPR}, pages 779--788.

\bibitem[Ren et~al., 2015]{ren2015faster}
Ren, S. et~al. (2015).
\newblock Faster {R-CNN}: Towards real-time object detection with region
  proposal networks.
\newblock In {\em NeurIPS}, pages 91--99.

\bibitem[Shimodaira, 2000]{shimodaira2000covariate}
Shimodaira, H. (2000).
\newblock Improving predictive inference under covariate shift by weighting the
  log-likelihood function.
\newblock {\em J. Stat. Plan. Inference}, 90:227--244.

\bibitem[Shmelkov et~al., 2017]{shmelkov2017incremental}
Shmelkov, K. et~al. (2017).
\newblock Incremental learning of object detectors without catastrophic
  forgetting.
\newblock In {\em ICCV}, pages 3400--3409.

\bibitem[van~de Ven and Tolias, 2019]{vandeven2019three}
van~de Ven, G.~M. and Tolias, A.~S. (2019).
\newblock Three scenarios for continual learning.
\newblock arXiv:1904.07734.

\bibitem[Zhou et~al., 2023]{zhou2023dgsurvey}
Zhou, K. et~al. (2023).
\newblock Domain generalization: A survey.
\newblock {\em IEEE TPAMI}, 45:4396--4415.

\end{thebibliography}

\end{document}